\documentclass[runningheads]{llncs}
\usepackage[T1]{fontenc}
\usepackage{graphicx}
\usepackage{booktabs}
\usepackage{orcidlink}
\usepackage{amsmath}
\usepackage{graphicx}
\usepackage{float}
\usepackage{algorithm}
\usepackage{algorithmic}
\usepackage{amssymb}
\usepackage{comment}
\usepackage{amsfonts}
\usepackage{tabularx}
\usepackage{threeparttable}
\usepackage{multicol}
\usepackage{multirow}
\usepackage{array}
\usepackage[misc]{ifsym}

\newcommand{\corr}{(\Letter)}
\newcommand{\ouralgo}{\texttt{CSAF}}
\usepackage[labelformat=simple]{subcaption}
\begin{document}

\title{\ouralgo: Machine Learning for Survival Analysis in Colon Cancer}

\titlerunning{Machine Learning for Survival Analysis in Colon Cancer}
\author{Lorenzo Caglioti\inst{1,2} \orcidlink{0009-0009-8811-9068} \corr \and
Franco Rugolon\inst{1} \orcidlink{0000-0002-7693-0576} \and
Daniele M. Papetti \inst{2,3} \orcidlink{0000-0002-3574-6027} \and
Ioanna Miliou\inst{1} \orcidlink{0000-0002-1357-1967}}

\authorrunning{L. Caglioti et al.}

\institute{1 DSV, Stockholm University, Stockholm, Sweden \email{\{franco.rugolon,ioanna.miliou\}@dsv.su.se}\\
2 Department of Informatics, Systems and Communication, University of Milano-Bicocca, Milan, Italy \\ \email{ l.caglioti1@campus.unimib.it, daniele.papetti@unimib.it}\\
3 Bicocca Bioinformatics, Biostatistics and Bioimaging Research Center, Monza, Italy}

\maketitle              

\begin{abstract}
Stage II-III colon cancer patients with similar pathological stages may experience substantially different recurrence and survival outcomes, highlighting the need for improved prognostic stratification. Machine learning (ML) models may support this task by combining clinical, pathological, and biomarker information, but their evaluation should reflect the data realistically available at the clinical decision point. We present \ouralgo{}, a survival analysis framework evaluated on a curated cohort of 519 stage II-III colon cancer patients. Overall Survival and Disease-free survival are modeled as time-to-event outcomes using Cox Proportional Hazard, Random Survival Forest, Survival Support Vector Machine, and XGBoost Accelerated Failure Time models, evaluated against a clinician-defined score under a nested grouped cross-validation scheme designed to prevent information leakage. We also introduce \ouralgo\texttt{-2S}, a two-stage variant in which classifier-predicted recurrence probabilities are incorporated as an additional prognostic feature. 
Models trained with the observed follow-up-derived recurrence variable achieved high apparent performance, inflated by temporal leakage since this variable is not available at the time of surgery. When restricted to perioperative clinical and biomarker-derived variables, performance decreased to clinically realistic estimates comparable to the clinician-defined score. The two-stage variant provided only limited additional improvement in this cohort.
These findings highlight the importance of temporal consistency in predictor selection, careful validation of prognostic models, and benchmarking ML models against simple clinical scores in structured oncology cohorts.

\end{abstract}

\section{Introduction}

Colorectal cancer (CRC) is among the leading causes of cancer-related mortality worldwide despite substantial advances in screening, surgery, and adjuvant therapies~\cite{bray2024global,siegel2026cancer}.
Although tumor staging systems, such as tumor nodes metastasis (TNM) classification, remain the standard framework for prognostic stratification, patients with the same pathological stage often experience markedly different clinical outcomes~\cite{xu2024prediction,goh2024multivariable}.
At the same time, immune-related and molecular biomarkers 
have emerged as potentially relevant predictors of CRC prognosis and recurrence~\cite{goh2024multivariable}; thus motivating the development of prognostic models capable of integrating clinicopathological, molecular, and immunological biomarkers beyond conventional staging systems to improve patient-specific risk stratification ~\cite{xu2024prediction,goh2024multivariable,vieira2025machine}. 

\begin{figure}[ht]
    \centering
    \includegraphics[width=0.6 \linewidth]{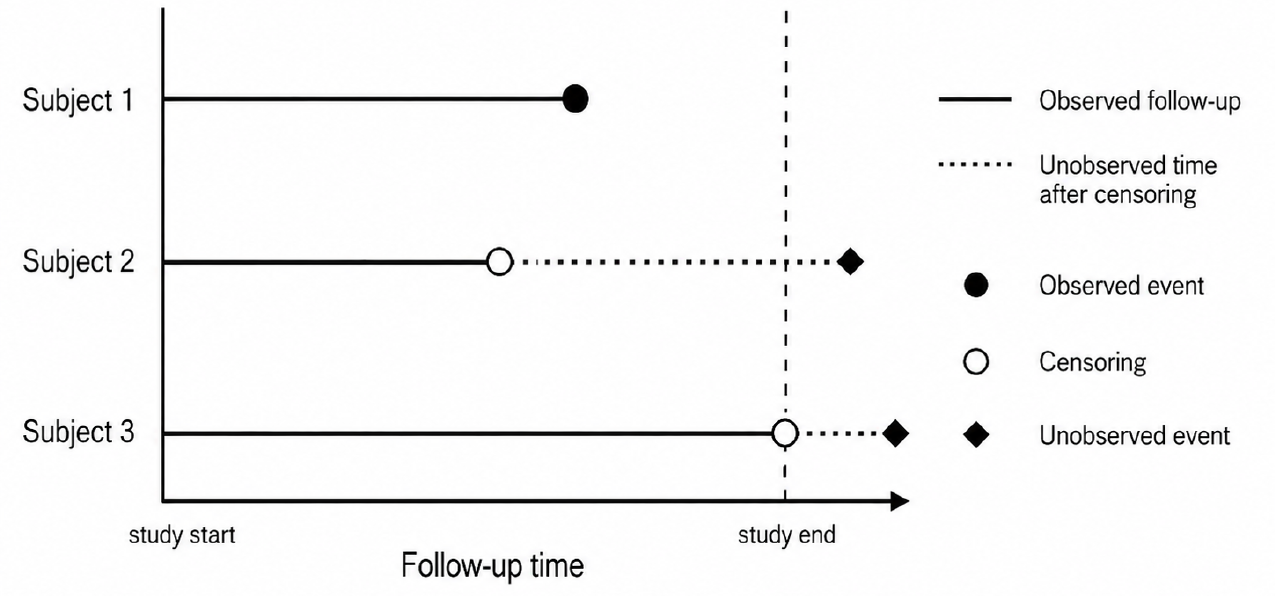}
    \caption{Schematic representation of follow-up patterns in survival data. Patients are observed from a defined baseline, such as surgery, until recurrence, death, loss to follow-up, or the end of the study period.\protect\footnotemark}
    \label{fig:1}
\end{figure}

In particular, postoperative recurrence is one of the strongest determinants of long-term survival and disease progression in stage II and III CRC patients ~\cite{xu2024prediction,chen2022prediction}, making it a critical endpoint for prognostic modeling. Capturing not just \emph{whether} but \emph{when} events such as recurrence or death occur requires time-to-event (survival) models, which account for censored follow-up data. Survival data typically include observed events, right-censored observations in which the event is not observed before follow-up ends (e.g., the patient drops out of the study), and administrative censoring at the end of the study, as shown in Figure~\ref{fig:1}.

\footnotetext{Adapted from Figure 3.1 in \emph{Machine Learning for Survival Analysis}, \url{https://www.mlsabook.com/P1C4_survival.html}.}

Recent Machine Learning (ML) advances have enabled prognostic models capable of capturing complex relationships among clinical, molecular, and biomarker-derived variables~\cite{vieira2025machine}. 
In CRC, classification-based approaches, such as Random Forests (RFs) and Artificial Neural Networks, have been used to estimate postoperative recurrence or mortality~\cite{rugolon2026multimodal,alinia2024predicting}; however, such models reduce survival outcomes to fixed-time binary endpoints and do not natively account for censored observations. Survival-specific methods, such as Cox Proportional Hazards (CoxPH) models and Random Survival Forests (RSF)~\cite{ishwaran2008random}, have therefore been increasingly explored for CRC prognosis~\cite{adatorwovor2025comparison}.

Nevertheless, these developments have not fully resolved key methodological challenges in many ML-based prognostic pipelines. In particular, recurrence-related variables, metastasis descriptors, or follow-up-derived annotations may only become available after disease progression or longitudinal clinical follow-up. While these variables may substantially improve apparent predictive performance, they may also introduce temporal information leakage, leading to overly optimistic estimates that rely on information not clinically available at the time of surgery or treatment planning ~\cite{collins2021protocol,kapoor2022leakage,sendak2020path}. This issue is particularly relevant in CRC prognosis, where recurrence patterns are strongly associated with survival outcomes and may unintentionally introduce information related to future disease progression into predictive models ~\cite{chen2022prediction,kapoor2022leakage}.

To address these limitations, we propose \ouralgo, an ML framework for survival analysis in patients with colon cancer. The proposed approach restricts prognostic modeling to perioperative clinicopathological and biomarker-derived variables available at the time of surgery. Since postoperative recurrence is one of the strongest determinants of survival in this population, we further investigate whether a model-predicted recurrence probability, derived solely from these variables, can preserve some of this prognostic signal without introducing temporal leakage, through a two-stage variant denoted \ouralgo\texttt{-2S}.

\noindent The main contributions of this work are:
\begin{itemize}
    \item \ouralgo, a colon cancer survival analysis framework preserving temporal consistency with the clinical decision point;
    \item a benchmark of several survival models against a clinician-defined baseline score, using a grouped cross-validation design to prevent information leakage;
    \item a quantification of the impact of replacing follow-up-derived recurrence labels with classifier-predicted recurrence probabilities in \ouralgo\texttt{-2S}, isolating the contribution of observed versus predicted recurrence information;
    \item a complementary model evaluation including calibration using the Integrated Brier Score (IBS)~\cite{graf1999assessment}, feature attribution performed using SHAP ~\cite{lundberg2017unified}, and Kaplan-Meier risk stratification~\cite{kaplan1958nonparametric}. 
\end{itemize}

\section{Background}

Recent studies focused on postoperative recurrence prediction in stage II-III CRC patients using clinicopathological variables extracted from pathology reports and electronic medical records~\cite{chen2022prediction,goh2024multivariable}. 
Multiple supervised learning approaches, including Logistic Regression (LR), RFs, SVMs, and Decision Trees (DTs), have been evaluated for recurrence prediction after surgical treatment, with age and lymph node ratio emerging among the most relevant predictors~\cite{chen2022prediction}.
Multivariable prognostic frameworks integrating clinicopathological variables with imaging, genetic, and immunohistochemical biomarkers have also been proposed for recurrence stratification~\cite{goh2024multivariable}.

For survival prediction, integrating clinicopathological variables with proteomic measurements derived from formalin-fixed paraffin-embedded tissue samples has been shown to improve Overall Survival (OS) prediction in stage II-III CRC patients compared with models based solely on clinical variables ~\cite{xu2024prediction}.
Similarly, combined clinical and transcriptomic approaches using mRNA, miRNA, and lncRNA profiles have been explored to improve survival prediction and biomarker identification through feature-selection and ML-based strategies ~\cite{vieira2025machine}.

Beyond single-stage prognostic models~\cite{chen2022prediction,xu2024prediction,vieira2025machine,goh2024multivariable}, two-stage learning strategies have been explored in cancer survival prediction, including tree ensemble frameworks for CRC survivability~\cite{wang2019tree}, classification-regression pipelines for breast cancer~\cite{sedighi2021two}, and global-to-specific mortality estimation~\cite{oh2021two}. These studies suggest that multi-stage learning can be useful when a single model may not adequately capture different prognostic patterns across patient groups or outcome definitions~\cite{adatorwovor2025comparison}.

Nevertheless, several methodological limitations remain insufficiently addressed in current ML-based prognostic studies.
Temporal leakage, preprocessing contamination, and train-test dependency violations have been identified as recurrent sources of overoptimistic performance estimation and poor reproducibility in ML-based scientific research ~\cite{kapoor2022leakage}.
Moreover, even if methodological initiatives such as TRIPOD-AI~\cite{collins2021protocol} and PROBAST-AI~\cite{wolff2019probast} emphasize transparent reporting, calibration assessment, rigorous validation strategies, and standardized risk-of-bias evaluation for AI-based prediction models, the aforementioned CRC prognostic pipelines still vary substantially in cohort construction, feature engineering strategies, validation design, and handling of temporally downstream clinical information during model development.

\section{\ouralgo: Colon Cancer Survival Analysis Framework} 
\begin{figure}[ht]
    \centering
    \begin{subfigure}[t]{0.44\textwidth}
        \centering
        \includegraphics[width=\linewidth]{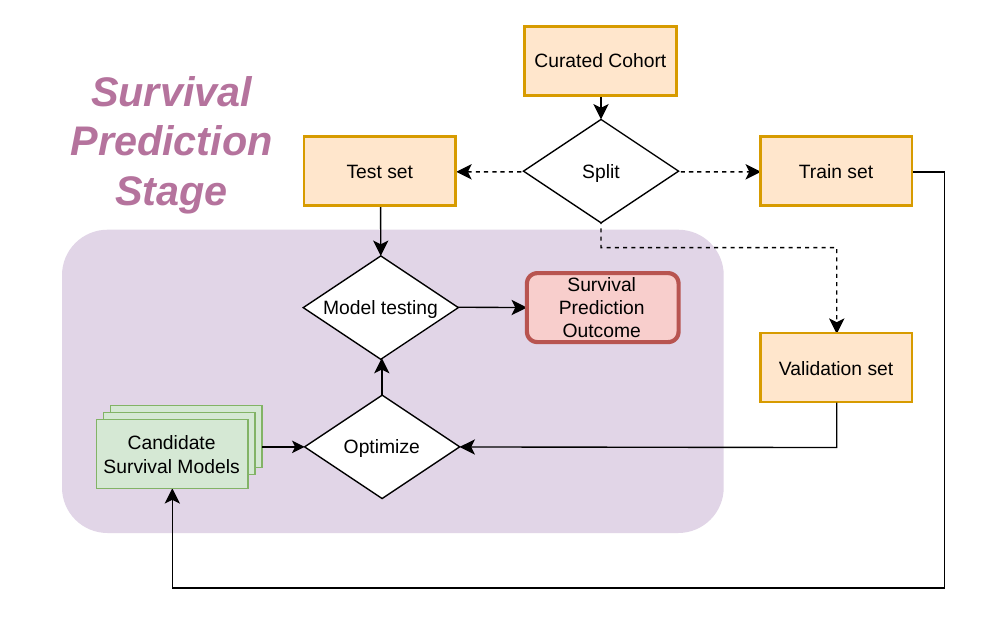}
        \caption{\ouralgo}
        \label{fig:flowchart_survival}
    \end{subfigure}
    \hfill
    \begin{subfigure}[t]{0.54\textwidth}
        \centering
        \includegraphics[width=\linewidth]{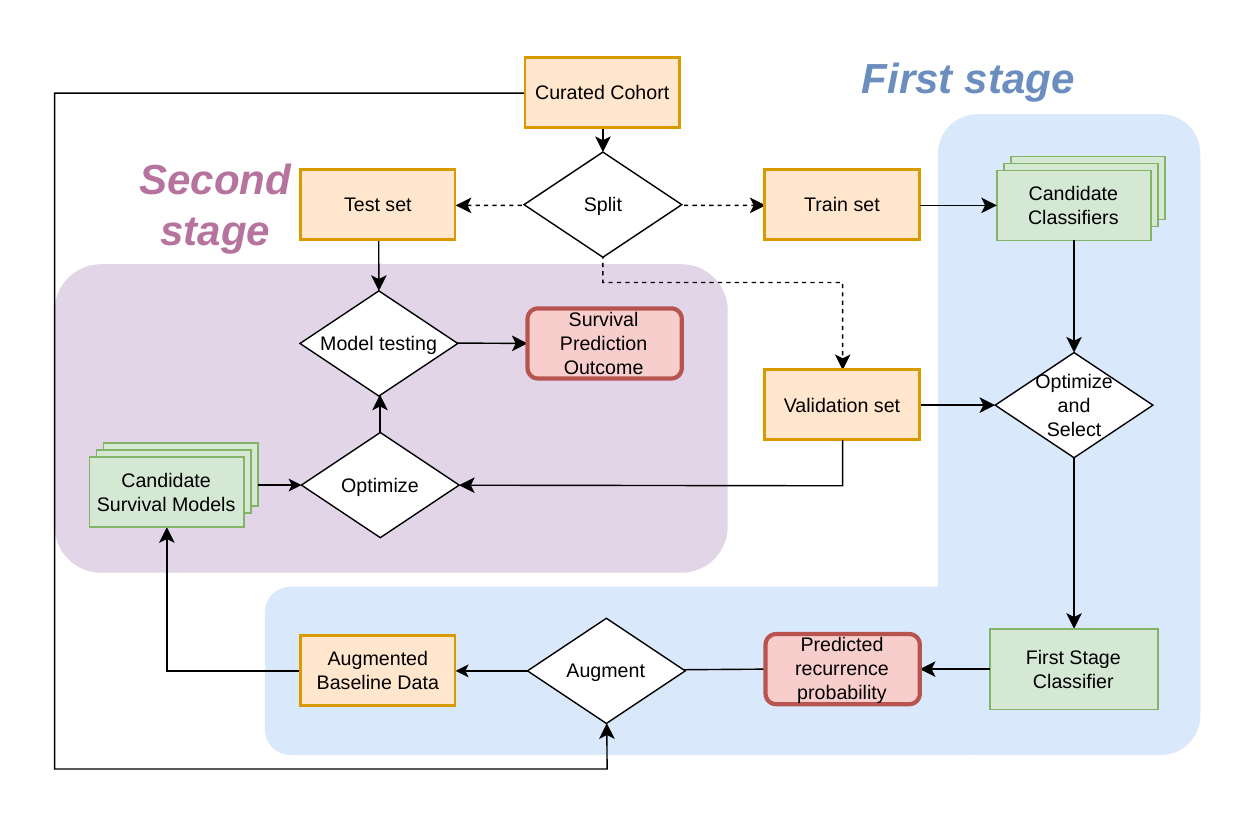}
        \caption{\ouralgo\texttt{-2S}}
        \label{fig:workflow}
    \end{subfigure}
    \caption{\ouralgo{} and \ouralgo\texttt{-2S} Workflows.}
    \label{fig:both}
\end{figure}

This study introduces \ouralgo, a survival analysis framework for patients with colon cancer, illustrated in Figure~\ref{fig:flowchart_survival}, which leverages perioperative clinicopathological variables and raw biomarker-derived variables available at the time of surgery. To assess the prognostic contribution of recurrence information, we extend \ouralgo{} by incorporating classifier-predicted recurrence probabilities as an additional feature to the survival models; in this two-stage variant, denoted as \ouralgo\texttt{-2S} (Figure~\ref{fig:workflow}), recurrence classification constitutes the first stage and survival analysis the second.

\subsection{Dataset and preprocessing}
\label{sec:dataset}
This study is based on a retrospective cohort derived from a Nordic adjuvant CRC trial including patients with stage II and III colon cancer enrolled between 1991 and 1997~\cite{glimelius2005adjuvant}.
Patients younger than 75 years old are randomized to surgery alone or surgery followed by adjuvant 5-FU-based chemotherapy. The original cohort included 520 patients, with follow-up censored at 120 months. After checking data validity, one patient is excluded due to a chronological inconsistency in which the recorded time to relapse/metastasis exceeded the recorded OS time. 

Patient-level variables include demographic information, treatment assignment, tumor location, clinical stage, tumor differentiation, immune-related bio-markers, molecular markers, and survival outcomes. Tumor location is categorized as proximal or distal colon. Proximal tumors are defined as tumors located in the caecum, ascending, or transverse colon; distal tumors are defined as tumors located in the left flexure, descending, or sigmoid colon. Tumor differentiation is grouped into low-grade (well or moderately differentiated) and high-grade (poorly differentiated) tumors.

Immune-related and molecular biomarkers are assessed on primary tumor tissue. HLA-A*02 genotype was determined by conventional PCR. MHC class I expression, HLA-G expression, CD8+ lymphocyte infiltration, HER3 expression, and mismatch repair-related markers are assessed by immunohistochemistry. Mismatch repair status is evaluated through MLH1 and MSH2 expression; tumors with absent nuclear staining are classified as MMR-deficient. CD8+ lymphocyte infiltration is evaluated in intratumoral, stromal, and invasive margin compartments.

Two prognostic endpoints are considered: Disease-Free Survival (DFS) and OS, represented by time-to-event variables (\texttt{DFS\_months}, \texttt{OS\_months}) and event indicators (\texttt{DFS\_event} for recurrence, \texttt{OS\_event} for death).
Right-censored observations are retained in the survival analysis.


The predictor variables comprise perioperative clinicopathological variables and the full set of raw biomarker-derived variables described above (hereafter, baseline variables), without aggregation into predefined clinical risk scores. Categorical variables are numerically encoded before model training; continuous and ordinal variables are retained as quantitative predictors after preprocessing. Missing values in numerical predictors are handled by median imputation. 

Variables directly describing recurrence patterns or location are excluded from the predictor set to preserve temporal consistency with the prediction task. In particular, \texttt{Recurrence\_cat}, a categorical variable encoding the observed recurrence pattern during follow-up (no recurrence, local relapse, or distant metastasis), is not used as a predictor by \ouralgo{} or \ouralgo\texttt{-2S}; it is retained only as a leakage reference, to quantify how much apparent performance is attributable to follow-up-derived information (Section~\ref{sec:survival_results}). Instead, in the \ouralgo\texttt{-2S} variant, recurrence risk is first estimated from the baseline variables in the prediction stage, and the predicted recurrence probability is used as a model-derived prognostic feature, as described in Section~\ref{sec:two-stage}.

\subsection{Survival Analysis}

The clinician-defined score is constructed from nine prognostic variables (Table~\ref{tab:clinical_score}), each assigned an ordinal weight oriented so that higher values indicate a more favorable prognostic profile. The weights are summed and divided by the number of non-missing variables, so that patients with incomplete data are not penalized. The normalized value is mapped onto a five-level ordinal score (higher = better prognosis), and patients are stratified into low-risk (scores 4-5), intermediate-risk (score 3), and high-risk (scores 1-2) groups.
\begin{table}[t]
\centering
\caption{Clinician-defined prognostic score: variable weights. Higher
weights indicate a more favorable prognostic profile.}
\label{tab:clinical_score}
\resizebox{0.60\textwidth}{!}{%
\begin{tabular}{llc}
\toprule
Variable & Categories & Weights \\
\midrule
Gender           & Female / Male                        & 2 / 1 \\
Age              & Young (29-65) / Old (66+)           & 2 / 1 \\
Clinical stage   & B / C                                & 2 / 1 \\
Tumor differ.    & High / Medium / Low                  & 3 / 2 / 1 \\
HLA-A2 status    & Positive / Negative                  & 2 / 1 \\
MMR status       & Deficient / Proficient               & 2 / 1 \\
HER-3 expression & Low / High                           & 2 / 1 \\
CD8+ infiltration & Best / Medium / Worst               & 3 / 2 / 1 \\
HLA-G expression & Negative / Positive                  & 2 / 1 \\
\bottomrule
\end{tabular}}
\end{table}

Survival analysis includes the original clinical scoring algorithm, CoxPH regression, RSF, Survival SVM (SSVM), and XGBoost Accelerated Failure Time (AFT) models, combining survival analysis from multiple model families, using separate models for DFS and OS, developed using the corresponding time-to-event variables and event indicators. 

CoxPH regression is included as an interpretable statistical baseline. The RSF model is included because it can handle right-censored time-to-event data and model nonlinear relationships among predictors without relying on proportional hazards assumptions ~\cite{ishwaran2008random}. The XGBoost AFT model is evaluated as a boosting-based survival model capable of incorporating censored observations through lower and upper survival-time bounds~\cite{chen2016xgboost,barnwal2022survival}. Finally, the SSVM model is included as an additional survival-learning approach based on support-vector formulations for censored time-to-event prediction~\cite{van2007support,polsterl2015fast}.


Survival model performance is evaluated using the concordance index (C-index), which measures the model's ability to correctly rank patients by survival risk while accounting for censoring. 

\subsection{\ouralgo{}\texttt{-2S}: adding the predicted recurrence probability}
\label{sec:two-stage}
In addition to \ouralgo, we introduce \ouralgo{}\texttt{-2S}, as depicted in \ref{fig:workflow}, where in the first stage we incorporate the predicted recurrence probability. 
In the first stage, postoperative recurrence risk is modeled as a binary classification task using \texttt{DFS\_event} as the recurrence-related target variable. Multiple supervised ML classifiers are trained and compared, including LR, DT, RF, and Gradient Boosting classifiers.
Each classifier is trained on the baseline variables. Biomarkers are provided directly as model inputs after preprocessing, without predefined clinical risk aggregation rules.
The models are evaluated using the area under the precision-recall curve (AUPRC)~\cite{saito2015precision,haixiang2017learning}.

Recurrence classifiers serve two purposes. First, they are evaluated as standalone recurrence prediction models. Second, their predicted recurrence probabilities are used as model-derived recurrence-risk features in the recurrence-informed survival modeling stage.

The best classifier for downstream recurrence-risk generation is selected based on predictive performance and stability across the validation sets (see Section~\ref{sec:validation} for more details). Then, Out-of-fold predicted recurrence probabilities are generated for each patient, ensuring that each prediction is obtained from a model that has not been trained on the corresponding fold.

In the second stage, the predicted recurrence probability is incorporated as an additional prognostic feature together with the original perioperative clinical and biomarker-derived variables. 
To assess whether the recurrence probability adds any benefit to the survival analysis task, 
we compare the survival models trained only on the original variables against their corresponding models trained with the additional recurrence probability. 

\subsection{Model explainability and risk stratification}

Survival model calibration is assessed using the IBS~\cite{graf1999assessment} over the 12–60 month interval, which measures how well predicted survival probabilities match observed outcomes over time; lower values indicate better calibration.

Feature attribution is performed using SHAP values~\cite{lundberg2017unified} for \ouralgo{} and \ouralgo\texttt{-2S}, to identify the variables driving individual predictions and to assess how the inclusion of the predicted recurrence probability affects the model's behavior relative to the baseline-only variant.

Kaplan-Meier analysis~\cite{kaplan1958nonparametric} is used for risk stratification, evaluating whether model-derived risk scores can separate patients into clinically distinct survival groups. Together, these analyses are used to determine if and how the recurrence-risk feature contributes to model behavior beyond the prognostic information already captured by baseline variables.

\subsection{Validation strategy}
\label{sec:validation}
The 520 patients are partitioned into five cross-validation folds of 104 patients each, built by stratified assignment on the survival outcome so that the event rate and the follow-up-time distribution are balanced across folds, while keeping all records of a given patient within a single fold.
All models are tuned and evaluated with a nested cross-validation scheme that separates hyperparameter selection from performance estimation: a fold is used for final evaluation (the test fold) only after the model and its hyperparameters have been chosen on a distinct validation fold, so the test fold never influences any modeling decision.
For the \ouralgo{} survival models, the outer loop is a leave-one-fold-out procedure: each fold serves once as the test fold ($n = 104$), while the remaining four (the development set, $n = 416$) are used to select hyperparameters through an inner five-fold cross-validation, in which each inner fold ($n = 83$ or $84$) serves in turn as the validation fold and the remaining $332$--$333$ patients are used for training. The configuration with the highest mean inner-validation C-index is refit on the full development set of $416$ patients and evaluated once on the test fold. Performance is summarized as the mean and standard deviation of the C-index across the five test folds.
For \ouralgo\texttt{-2S}, the same nested principle is applied.
All preprocessing (e.g., median imputation and feature augmentation) is fitted on the training folds of each split and then applied to the corresponding validation and test folds, to limit information leakage.




Hyperparameters are tuned by grid search: for each model, every candidate configuration is scored by inner cross-validation over the non-test folds, and the configuration with the highest mean validation metric (C-index for the survival models, AUPRC for the recurrence classifiers) is retained, refit on all non-test folds, and evaluated once on the held-out test fold. CoxPH, RSF, SSVM, and XGBoost AFT are tuned separately for OS and DFS. The same scheme is applied to \ouralgo\texttt{-2S}, whose first-stage recurrence probabilities are generated out-of-fold on the training folds; all four survival models are evaluated as second-stage models for OS prediction. Reported results, therefore, always correspond to configurations selected on validation folds, never on the test fold.

\section{Results}

\begin{table}[t]
\centering
\caption{Descriptive statistics of the analytical cohort. Values are presented as median [IQR] for the continuous variables, and as number (percentage) for the categorical ones.}

\label{tab:baseline_characteristics_os}
\scriptsize

\begin{threeparttable}
\resizebox{0.80 \linewidth}{!}{
\begin{tabularx}{\textwidth}{>{\raggedright\arraybackslash}p{3.6cm}
                                >{\raggedright\arraybackslash}p{2.5cm}
                                ccc}
\toprule
& & Overall & \multicolumn{2}{c}{OS event} \\
\cmidrule(lr){4-5}
Characteristic & Category &  & No & Yes \\
\midrule
n &  & 519 & 272 & 247 \\
\addlinespace[ 3pt]
Age at surgery, years & Continuous & 66.0 [59.0--72.0] & 65.0 [59.0--70.0] & 67.0 [60.5--72.0] \\
\addlinespace[ 3pt]
Examined lymph nodes & Continuous & 1.0 [0.0--4.0] & 1.0 [0.0--4.0] & 2.0 [0.0--4.0] \\
\addlinespace[ 3pt]
Metastatic lymph nodes & Continuous & 0.0 [0.0--1.0] & 0.0 [0.0--1.0] & 1.0 [0.0--2.0] \\
\addlinespace[ 3pt]
Mean CD8 infiltration & Continuous & 2.0 [1.5--2.7] & 2.3 [1.7--3.0] & 2.0 [1.3--2.7] \\
\addlinespace[ 3pt]
Sex & Female & 248 (47.8) & 140 (51.5) & 108 (43.7) \\
 & Male & 271 (52.2) & 132 (48.5) & 139 (56.3) \\
\addlinespace[ 3pt]
Clinical stage & B & 230 (44.3) & 150 (55.1) & 80 (32.4) \\
 & C & 289 (55.7) & 122 (44.9) & 167 (67.6) \\
\addlinespace[ 3pt]
Tumour differentiation & Good & 107 (21.4) & 50 (18.9) & 57 (24.3) \\
 & Moderate & 344 (68.9) & 183 (69.3) & 161 (68.5) \\
 & Poor & 48 (9.6) & 31 (11.7) & 17 (7.2) \\
\addlinespace[ 3pt]
Tumour side & Right-sided & 291 (56.3) & 154 (57.0) & 137 (55.5) \\
 & Left-sided & 226 (43.7) & 116 (43.0) & 110 (44.5) \\
\addlinespace[ 3pt]
Treatment & Surgery alone & 275 (53.0) & 138 (50.7) & 137 (55.5) \\
 & Surgery + adjuvant chemotherapy & 244 (47.0) & 134 (49.3) & 110 (44.5) \\
\addlinespace[ 3pt]
MSI status & MSS / pMMR & 383 (79.1) & 190 (74.5) & 193 (84.3) \\
 & MSI / dMMR & 101 (20.9) & 65 (25.5) & 36 (15.7) \\
\addlinespace[ 3pt]
HLA/MMR group & A & 38 (9.7) & 25 (12.1) & 13 (7.0) \\
 & B & 182 (46.4) & 91 (44.0) & 91 (49.2) \\
 & C & 127 (32.4) & 63 (30.4) & 64 (34.6) \\
 & D & 45 (11.5) & 28 (13.5) & 17 (9.2) \\
\addlinespace[ 3pt]
HLA-A2 & Negative & 234 (46.6) & 119 (44.9) & 115 (48.5) \\
 & Positive & 268 (53.4) & 146 (55.1) & 122 (51.5) \\
\addlinespace[ 3pt]
HLA-G & Negative & 366 (72.2) & 194 (72.4) & 172 (72.0) \\
 & Positive & 27 (5.3) & 10 (3.7) & 17 (7.1) \\
 & High expression & 114 (22.5) & 64 (23.9) & 50 (20.9) \\
\bottomrule
\end{tabularx}
}
\end{threeparttable}
\end{table}

\subsection{Cohort characteristics and outcome distribution}
Events of OS were observed in 247 patients (47.6\%), while 272 patients were censored. DFS events were observed in 165 patients (31.8\%), while 354 patients were censored. Median OS and DFS follow-up times were 83 and 77 months, respectively. Recurrence-related event rates were balanced across the cross-validation folds by design (stratified assignment on the survival outcome), keeping each held-out fold representative of the full cohort. Patient records were never split across folds, so that grouped (fold-level) cross-validation still avoids patient-level information leakage while providing stable, comparable performance estimates. 
Clinical stage was distributed between stage B (44.3\%) and stage C (55.7\%). Missingness varied across variables, with the highest missingness observed for the number of metastatic lymph nodes. Descriptive statistics of the analytical cohort, including demographic, clinical, and biomarker-derived variables, are summarized in Table~\ref{tab:baseline_characteristics_os}.

\subsection{Survival analysis and effect of follow-up-derived recurrence information}
\label{sec:survival_results}

Survival analysis for OS and DFS was evaluated using the CoxPH, RSF, SSVM, and XGBoost AFT models. The clinician-defined score was used as the main clinical comparator.

Models were first trained on the full feature set, including \texttt{Recurrence\_cat} (results in Table~\ref{tab:survival_comparison}). With this feature set, all ML models substantially outperformed the clinician-defined score. For OS, CoxPH achieved the highest C-index (0.762), followed by RSF and XGBoost AFT (0.760), and SSVM (0.700), compared to 0.611 for the clinician-defined score.
For DFS, XGBoost AFT led with a C-index of 0.925, followed by RSF (0.912), CoxPH (0.909) and SSVM (0.891),  against a clinician-defined score of 0.623.

\begin{table}[t]
\centering
\caption{Survival model performance with and without \texttt{Recurrence\_cat}. Performance is reported as the mean C-index $\pm$ standard deviation across the five held-out test folds of the nested cross-validation, with the hyperparameters being selected on inner validation folds only.}

\label{tab:survival_comparison}
\begin{threeparttable}
\resizebox{0.80 \linewidth}{!}{
\begin{tabular}{lcccc}
\toprule
& \multicolumn{2}{c}{With \texttt{Recurrence\_cat}} & \multicolumn{2}{c}{Without \texttt{Recurrence\_cat}} \\
\cmidrule(lr){2-3} \cmidrule(lr){4-5}
Model & OS C-index & DFS C-index & OS C-index & DFS C-index \\
\midrule
CoxPH  & \textbf{0.762 $\pm$ 0.023} & 0.909 $\pm$ 0.010 & \textbf{0.636 $\pm$ 0.033} & \textbf{0.623 $\pm$ 0.032} \\
RSF             & 0.760 $\pm$ 0.021 & 0.912 $\pm$ 0.009 & 0.608 $\pm$ 0.040 & 0.587 $\pm$ 0.031 \\
XGBoost AFT     & 0.760 $\pm$ 0.023 & \textbf{0.925 $\pm$ 0.007} & 0.622 $\pm$ 0.042 & 0.605 $\pm$ 0.034 \\
SSVM            & 0.700 $\pm$ 0.015 & 0.891 $\pm$ 0.008 & 0.625 $\pm$ 0.023 & 0.603 $\pm$ 0.042 \\
\midrule
Clinician score & 0.611 $\pm$ 0.044 & 0.623 $\pm$ 0.048 & 0.611 $\pm$ 0.044 & 0.623 $\pm$ 0.048 \\
\bottomrule
\end{tabular}}
\end{threeparttable}
\end{table}

Since \texttt{Recurrence\_cat} encodes observed disease progression collected after the baseline clinical decision point, its inclusion inflates model performance by encoding the future event rather than predicting it from information available at surgery. In stage II-III colon cancer, postoperative recurrence (particularly distant metastatic relapse) is the principal pathway to cancer-related death, so a variable that records this information carries almost a direct indication of subsequent survival.

After the removal of \texttt{Recurrence\_cat}, performance decreased substantially to a clinically realistic range, with ML models achieving C-index values comparable to, or slightly above, the clinician-defined score. CoxPH was the strongest performer for both OS and DFS, while RSF fell marginally below the clinical comparator for OS, and all models except CoxPH fell below it for DFS. The complete results are reported in Table~\ref{tab:survival_comparison}.

\subsection{\ouralgo{}\texttt{-2S}}
\label{sec:two_stage_results}

\paragraph{First stage: Prediction of postoperative recurrence.}

Recurrence prediction used \texttt{DFS\_event} as the target variable, which contained 165 positive events out of 519 patients, corresponding to a positive class prevalence of 0.318.

We report the results of the first-stage classifiers in Table~\ref{tab:stage1_classifier_comparison}.
Across all nested cross-validation iterations, LR achieved the highest mean AUPRC (0.425), followed by Gradient Boosting (0.383), DT (0.380), and RF (0.380). All models performed above the prevalence baseline, although the absolute improvement was moderate.
When the best classifier was selected within each split using the validation fold and evaluated on the held-out test fold, the mean selected test AUPRC was 0.413 $\pm$ 0.023, compared with a mean baseline of 0.318. The average lift over baseline was therefore +0.095. LR was selected as the first-stage classifier for downstream survival modeling because it had the highest mean external test AUPRC and the best stability-adjusted performance.

\begin{table}[h]
\centering
\caption{Comparison of first-stage recurrence classifiers. Best classifier highlighted in bold. Performance is reported as mean AUPRC $\pm$ standard deviation.}
\label{tab:stage1_classifier_comparison}
\begin{threeparttable}
\begin{tabular}{lccr}
\toprule
Classifier & Validation AUPRC  \\
\midrule
\textbf{Logistic Reg.} & \textbf{0.425 ± 0.067} \\
Gradient Boosting & 0.383 ± 0.054 \\
Decision Tree & 0.380 ± 0.068 \\
Random Forest & 0.380 ± 0.079  \\
\bottomrule
\end{tabular}
\end{threeparttable}
\end{table}

\paragraph{Second stage: Survival Prediction.}

The two-stage procedure was implemented within the same nested cross-validation framework, and the resulting models were compared with the survival models trained on the cleaned feature set after excluding \texttt{Recurrence\_cat}.

\begin{figure}
    \raggedleft
    \includegraphics[width=0.8\linewidth]{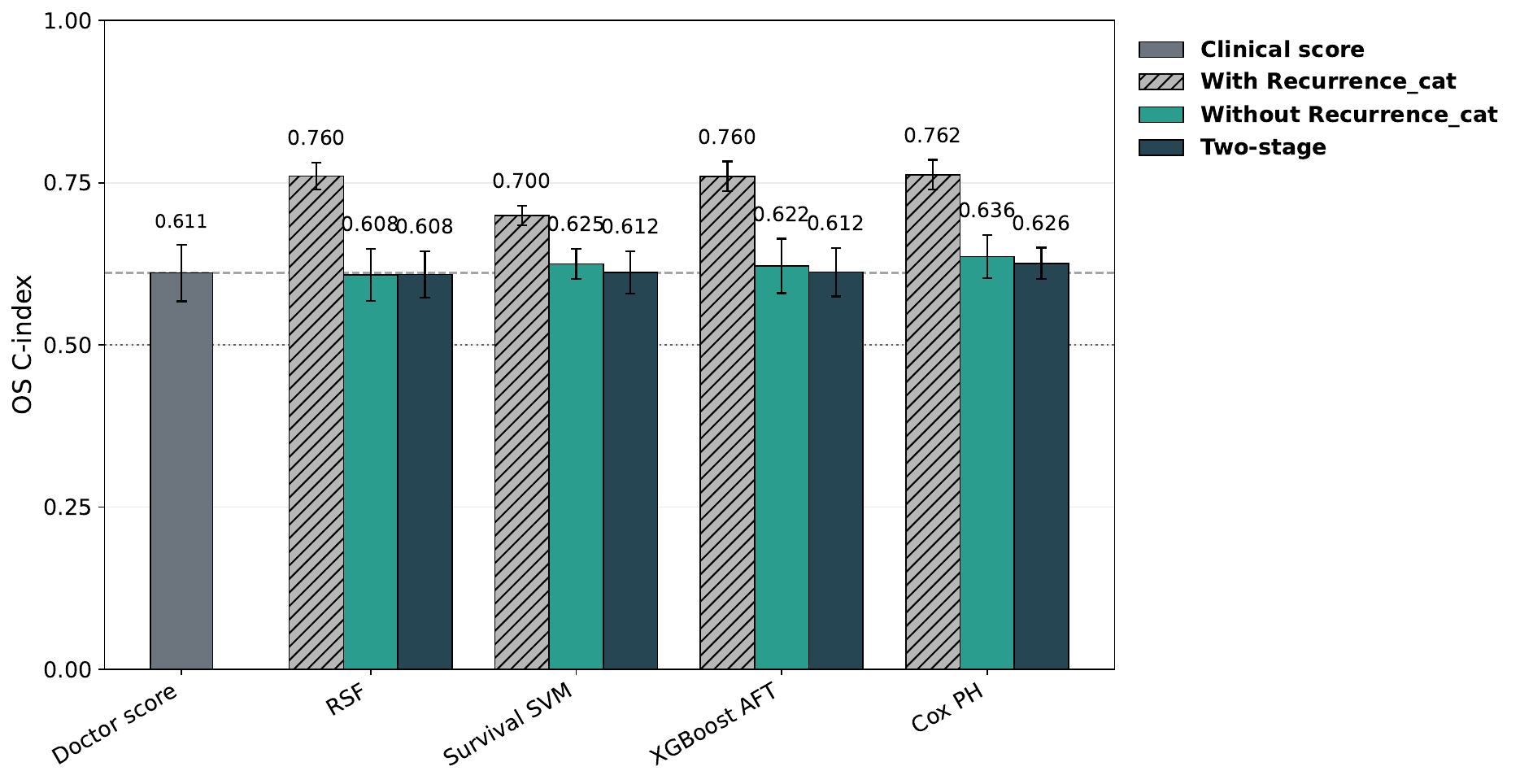}
    \caption{C-Index obtained by the clinical score, compared with each of the survival analysis models in the \ouralgo{} framework trained with and without the recurrence category and \ouralgo\texttt{-2S}.}
    \label{fig:C-index}
\end{figure}

As we observe in Figure ~\ref{fig:C-index}, adding the predicted recurrence probability did not produce a consistent improvement: across all four models, the OS C-index changed by at most two percentage points in either direction, with no model showing a meaningful gain. Paired Wilcoxon signed-rank tests confirmed that none of these differences were statistically significant (OS: p=0.20).

\subsection{Model calibration, explainability, and risk stratification}
\label{sec:explainability_results}

Calibration (IBS, 12-60 months) followed the same pattern as discrimination. Models using the full cleaned feature set including \texttt{Recurrence\_cat} showed the lowest IBS values, with 0.125 for OS and 0.065 for DFS. When \texttt{Recurrence\_cat} was excluded, RSF achieved IBS values of 0.167 for OS and 0.175 for DFS. The \ouralgo\texttt{-2S} RSF model produced essentially identical calibration, with IBS values of 0.166 for OS and 0.177 for DFS. Thus, predicted recurrence probability left calibration essentially unchanged relative to the RSF model trained only with baseline variables.

\begin{figure}[t]
    \centering
    \begin{subfigure}[t]{0.32\textwidth}
        \centering
        \includegraphics[width=\linewidth]{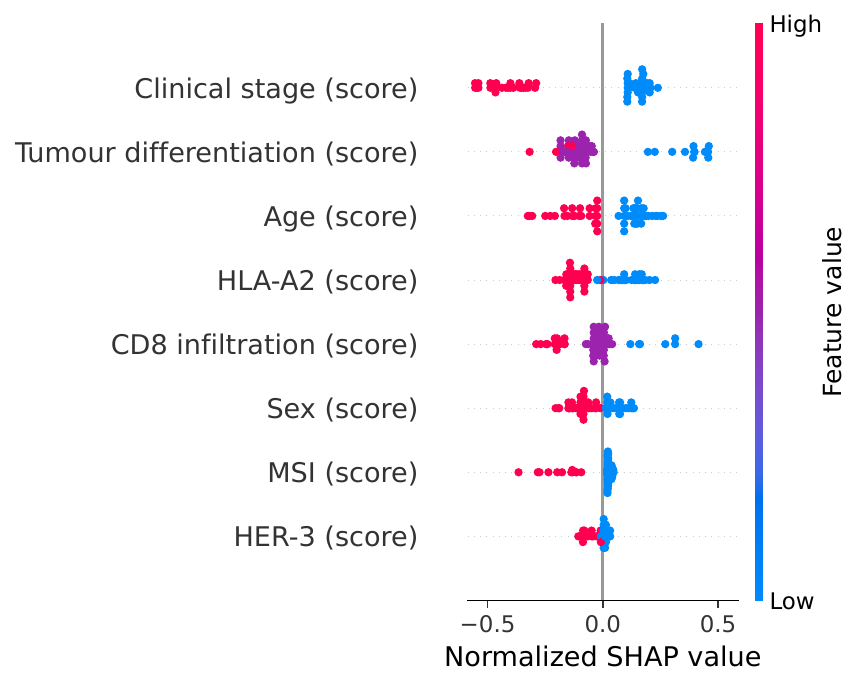}
        \caption{Clinical Score}
        \label{fig:shap_clin}
    \end{subfigure}
    \hfill
    \begin{subfigure}[t]{0.32\textwidth}
        \centering
        \includegraphics[width=\linewidth]{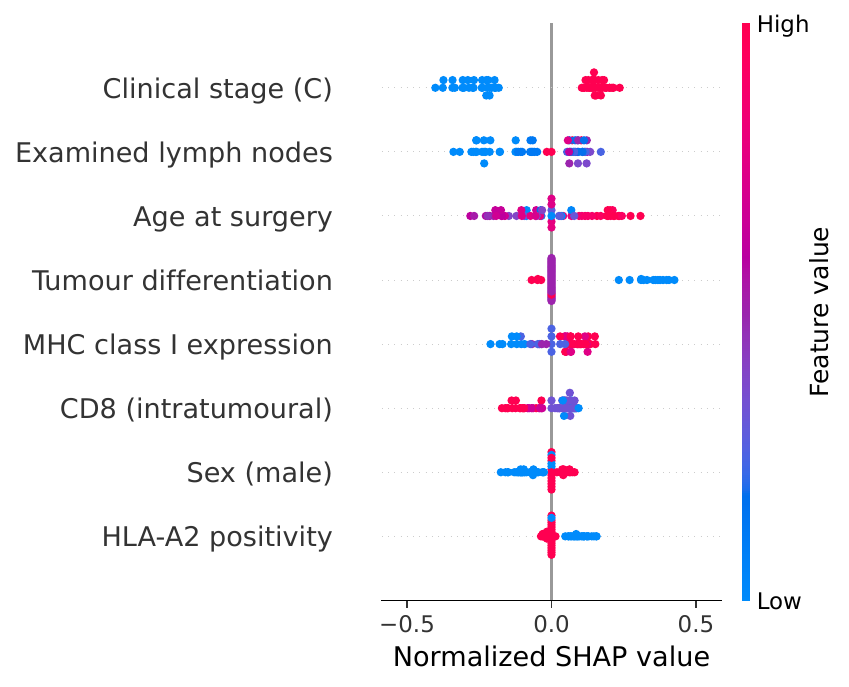}
        \caption{\ouralgo}
        \label{fig:shap_CSAF}
    \end{subfigure}
    \hfill
    \begin{subfigure}[t]{0.32\textwidth}
        \centering
        \includegraphics[width=\linewidth]{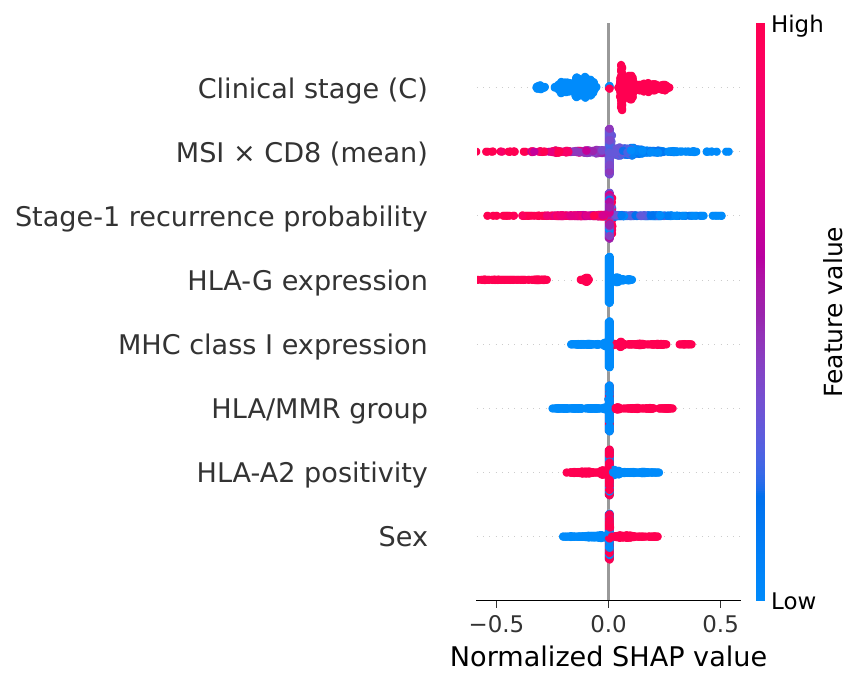}
        \caption{\ouralgo\texttt{-2S}}
        \label{fig:shap_CSAF_2}
    \end{subfigure}
    \caption{SHAP values for the clinical score, \ouralgo{}, and \ouralgo{}\texttt{-2S}.}
    \label{fig:shap_all}
\end{figure}

Figure \ref{fig:shap_all} shows SHAP value distributions for the clinical score, and CoxPH across the two \ouralgo{} variants. In the clinical score (Figure \ref{fig:shap_clin}), prognostic contributions are spread across clinical stage, tumour differentiation, age, HLA-A2, CD8, MSI, and HER-3, with clinical stage showing the largest positive impact. In CoxPH under \ouralgo{} (Figure \ref{fig:shap_CSAF}), clinical stage remains the dominant predictor, with prognostic signal distributed across immune and molecular features including MSI×CD8 interaction, HLA/MMR group, HLA-G, and MHC expression. When the predicted recurrence (relapse) probability is added in \ouralgo{}\texttt{-2S} (Figure \ref{fig:shap_CSAF_2}), it emerges among the top contributors in CoxPH, but the overall feature ranking is largely preserved. This consistency confirms that the predicted recurrence probability adds a modest complementary signal rather than replacing the prognostic information already captured by baseline variables.

\begin{figure}[b]
    \centering    \includegraphics[width=0.85\linewidth]{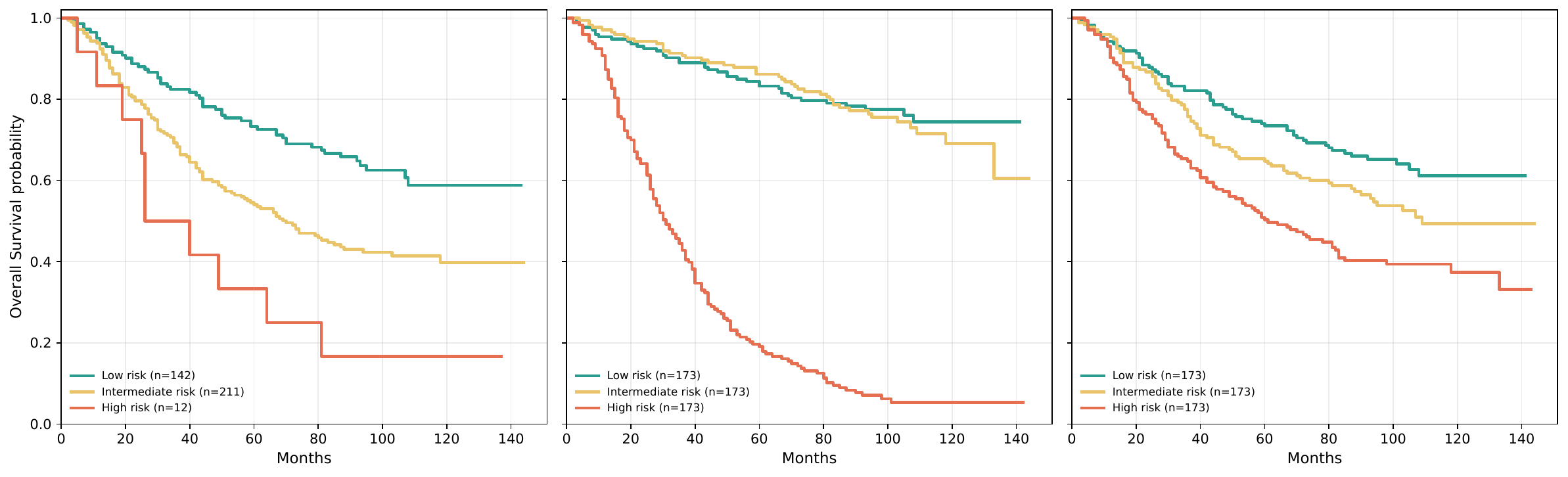}
    \caption{Kaplan-Meier survival curves for the clinical score, \ouralgo, and \ouralgo{}\texttt{-2S}.}
    \label{fig:km}
\end{figure}

Figure~\ref{fig:km} shows Kaplan-Meier overall-survival curves for the
clinician-defined score (left) and for CoxPH risk groups from the 1-stage
(centre) and 2-stage (right) \ouralgo{} variants.
Model-based groups are tertiles of predicted risk ($n = 173$ each), whereas the clinical score yields unbalanced strata ($n = 142/211/12$) on the subset with complete score components ($n = 365$).
The 1-stage variant isolated a high-risk tertile sharply but did not separate the low- and intermediate-risk groups, whereas the 2-stage variant ordered all three groups monotonically.
The clinician-defined score remained competitive with both, although its high-risk stratum contains only 12 patients and its curve should be interpreted with caution.

\section{Discussion}


This study developed and evaluated an ML pipeline for recurrence and survival analysis in stage II-III colon cancer. Survival-prediction performance depended substantially on whether recurrence-related follow-up information was included. Models trained on the full cleaned feature set, including \texttt{Recurrence\_cat}, achieved high C-index values, particularly for DFS. However, these results do not apply to perioperative decision-making, because \texttt{Recurrence\_cat} is not available at the time of surgery. Restricting models to baseline variables lowered performance to more realistic values, comparable to the clinician-defined scoring approach. \ouralgo\texttt{-2S} was then evaluated as an alternative strategy: instead of using \texttt{Recurrence\_cat} directly, recurrence probability was predicted from baseline variables and added to the survival model. This strategy did not significantly improve OS or DFS prediction over the model trained on baseline variables alone.

\subsection{Impact of recurrence-related follow-up information}

The comparison between the full feature set and the set excluding \texttt{Recurrence\_cat} is pivotal to interpreting the results. With \texttt{Recurrence\_cat} included, several models achieved C-index values above 0.75 for OS and above 0.90 for DFS. After removing it, performance decreased substantially across all survival models, especially for DFS, where C-index values dropped by 0.28–0.34 (see Section \ref{sec:survival_results}). This indicates that much of the apparent DFS performance was driven by recurrence-related information collected during follow-up. The OS decrease was smaller but still substantial, suggesting recurrence-related information also carried prognostic value for OS. Once \texttt{Recurrence\_cat} was removed, CoxPH and RSF performed similarly to the clinician-defined score, while more complex ML models did not consistently improve prediction.

This finding highlights the importance of aligning predictor availability with the intended clinical use of the model: a model meant to support perioperative risk stratification or adjuvant-treatment planning should use only  information available at or before that time point, since follow-up variables can inflate retrospective performance but cannot be used prospectively at the time of surgery.

\subsection{Clinical score and ML models}

The clinician-defined score remained a meaningful comparator throughout. Once \texttt{Recurrence\_cat} was removed, the clinical score matched or slightly exceeded most ML models for both endpoints - clinically relevant given that such scores are transparent, easy to apply, and grounded in known prognostic factors. More flexible ML models can capture nonlinear relationships and interactions among raw clinical and biomarker variables, but this flexibility is only useful if the additional signal is available at the prediction time and improves external performance. In this cohort, model complexity alone was not sufficient to guarantee improved performance over the clinical score.

\subsection{Explainability of recurrence prediction and the two-stage model}

The recurrence-classification task showed that baseline clinicopathological and biomarker-derived variables carried recurrence-related signal, though only moderately (Section \ref{sec:two_stage_results}). Several explanations for the limited two-stage effect are possible. First, the recurrence probability fed into the survival model may have been too noisy, given the first stage's only moderate discrimination. Second, recurrence risk may already be partly encoded by baseline clinical variables such as stage, lymph node-related features, tumor differentiation, and age. Third, DFS is itself closely related to recurrence, making predicted recurrence probability partly redundant with variables the survival model already uses. Finally, sample size may have limited the multi-stage model's ability to learn a stable additional signal. Therefore, the two-stage result should be read as methodologically informative rather than as a performance improvement: it shows that predicted recurrence probability can be incorporated into survival modeling without directly using observed recurrence descriptors, but that its usefulness depends on the strength and reliability of the recurrence prediction model.
\subsection{Biomarker interpretation}

Explainability analysis (Section \ref{sec:explainability_results}) showed that, once \texttt{Recurrence\_cat} was removed, the prognostic signal was distributed across clinical and biomarker-derived features rather than dominated by a single predictor. This supports using raw biomarker variables as model inputs rather than relying on predefined scores. However, the biomarker results should be treated as exploratory: feature importance methods can be unstable in small cohorts, especially with correlated predictors or substantial missingness, so these signals should not be interpreted as independently validated clinical biomarkers without further validation.

\section{Conclusion}
This study presents \ouralgo, a survival analysis framework for colon cancer patients that leverages perioperative clinicopathological and biomarker-derived variables available at the time of surgery to predict recurrence and long-term survival outcomes. In addition, a two-stage variant, \ouralgo\texttt{-2S}, was explored in which classifier-predicted recurrence probabilities were incorporated as an additional prognostic feature in the survival models. The results demonstrate that temporal consistency in predictor selection is essential for clinically meaningful ML-based prognosis in colon cancer: when restricted to baseline variables, ML survival models achieved moderate performance comparable to a clinician-defined score, while inclusion of follow-up-derived recurrence information yielded optimistic estimates not achievable prospectively. Several limitations should be acknowledged. The cohort is relatively small and derives from a single historical trial, and some biomarker variables exhibited substantial missingness, which may have affected model stability. Furthermore, the recurrence target was inferred from DFS, potentially conflating biological recurrence with the broader endpoint, and the landmark analysis remains exploratory and in-sample. Future work should evaluate the added prognostic value of predicted recurrence probability in larger datasets with more precise recurrence endpoints and assess clinical utility through decision-curve analysis and predefined treatment thresholds. Ultimately, building models that clinicians can trust requires not only predictive accuracy, but rigorous transparency about what information models rely on and when that information is truly available.

\section*{Acknowledgments}
This work is partially supported by the MUR under the grant ``Dipartimenti di Eccellenza 2023-2027'' of the Department of Informatics, Systems and Communication of the University of Milano-Bicocca, Milan, Italy. In addition, this work was in part financially supported by Digital Futures, Stockholm, Sweden. 
This work reflects only the authors’ views and opinions, neither the Ministry for University and Research nor the European Commission can be considered responsible for them.

%
%
%
%
\bibliographystyle{unsrt}
\bibliography{references}
\end{document}